\documentclass[11pt]{article}

\usepackage{arxiv}

\usepackage{amsmath,amssymb}
\usepackage{graphicx}
\usepackage{booktabs}
\usepackage{array}
\usepackage{placeins}
\usepackage{chngcntr}
\usepackage{xcolor}
\usepackage{microtype}
\usepackage{enumitem}
\usepackage[font=small,labelfont=bf]{caption}
\usepackage[numbers,sort&compress]{natbib}
\usepackage{xurl}
\usepackage{hyperref}

\usepackage{fontspec}
\usepackage{polyglossia}
\setmainlanguage{english}
\setotherlanguage{arabic}
\newfontfamily\arabicfont[Script=Arabic,Scale=1.08,BoldFont=Amiri-Bold.ttf]{Amiri-Regular.ttf}
\definecolor{arxivblue}{HTML}{0B3D6B}
\hypersetup{
  pdftitle={fihrIA-ASR: State-of-the-Art Speech Recognition and Semantic Evaluation for Moroccan Darija},
  pdfauthor={Anas Belfadil, Ismail Berrada},
  pdfsubject={cs.CL, cs.SD, eess.AS},
  pdfkeywords={Automatic Speech Recognition, Moroccan Darija, Code-Switching, Semantic Error Rate, Subword Tokenization, Edge Deployment},
  colorlinks=true,
  linkcolor=arxivblue,
  citecolor=arxivblue,
  urlcolor=arxivblue
}

\graphicspath{{figures/}}

\setlist[itemize]{topsep=3pt,itemsep=2pt,parsep=0pt,leftmargin=1.5em}
\setlist[enumerate]{topsep=3pt,itemsep=2pt,parsep=0pt,leftmargin=1.6em}

\title{fihrIA-ASR: State-of-the-Art Speech Recognition and Semantic Evaluation for Moroccan Darija}
\renewcommand{\shorttitle}{fihrIA-ASR: Speech Recognition and Semantic Evaluation for Moroccan Darija}
\renewcommand{\headeright}{Preprint}
\renewcommand{\undertitle}{Preprint}

\author{
  Anas Belfadil$^{1,2,3}$ \qquad Ismail Berrada$^{1,4}$ \\[0.6em]
  \normalfont\small $^{1}$fihrIA \quad $^{2}$Barcelona Supercomputing Center (BSC) \quad $^{3}$Universitat Politècnica de Catalunya (UPC) \\
  \normalfont\small $^{4}$Mohammed VI Polytechnic University (UM6P)
}
\date{}

\begin{document}
\maketitle

\begin{abstract}
Speech-language models now rival human transcription accuracy on standardized, high-resource languages, yet they remain brittle on the unstandardized, code-switched vernaculars spoken by billions of people daily. Moroccan Darija---spoken by more than 35 million people who routinely interleave Arabic, French, and English without a codified orthography---epitomizes this divide. Progress is impeded by two coupled bottlenecks: general-purpose multilingual tokenizers severely fragment dialectal morphology, inflating decoding latency, while surface edit-distance metrics such as Word Error Rate (WER) conflate benign spelling and script variation with acoustic recognition failure. Here we address modeling and evaluation jointly by pairing a dialect-adapted, open-weight speech recognition family (\textbf{fihrIA-ASR}; 0.6B and 1.7B parameters) with a human-validated, span-level \textbf{Semantic Error Rate (SER)} framework. Trained on 1.51 million decontaminated clips ($\approx 10{,}000\text{ hours}$) under a consistent bilingual script convention, our 89,000-token Darija tokenizer cuts subword fertility by 42\% ($2.29 \to 1.32$ tokens per word) and accelerates server inference by $1.65\times$ at unchanged accuracy. Across 2,006 native-speaker annotations, large language model (LLM) SER correlates strongly with human judgment (Spearman $\rho = 0.71$), reduces calibration error nearly seven-fold relative to WER (4.8 versus 33.2 percentage points), and outperforms 11 competing metrics. On held-out and external benchmarks, fihrIA-ASR 1.7B outperforms larger open-weight systems such as \texttt{mistralai/Voxtral-Mini-4B-Realtime-Arabic} (6.09\% mean SER; 6.24\% and 8.71\% CER on DarijaCS Prism and Probe) while running $7\times$ faster, and our 4-bit 0.6B counterpart transcribes speech at $6\times$ real time on a laptop CPU---providing a transferable blueprint for equitable, low-latency speech technology across unstandardized languages.
\end{abstract}

\keywords{Automatic Speech Recognition \and Moroccan Darija \and Code-Switching \and Semantic Error Rate \and Subword Tokenization \and Edge Deployment}

\section{Introduction}\label{sec:introduction}

Most of the world's spoken communication occurs in vernaculars that lack
a codified orthography and routinely blend multiple languages within a
single utterance. Yet modern automatic speech recognition (ASR) has been
engineered almost exclusively for high-resource languages whose
standardized writing systems provide a nearly one-to-one mapping from
acoustics to text. Moroccan Darija---the everyday spoken vernacular of
more than 35 million people across Morocco and its diaspora---sits
squarely at this fault line
\citep{mdvc2024, elouazizi2020manorm, sedrati2025darijawiki}. In natural
conversation, Moroccan Arabic morphology intertwines fluidly with French
and English vocabulary, and identical spoken words admit multiple valid
written realizations: borrowed terms alternate between Latin and
phonetic Arabic scripts (``potassium'' versus \textarabic{لبوتاسيوم}),
prepositions and conjunctions attach to or detach from adjacent nouns
(\textarabic{فستانفورد} versus \textarabic{في ستانفورد}), and numerals
alternate between digits and multi-word phrases (``40'' versus
\textarabic{أربعين}).

This linguistic elasticity creates two coupled bottlenecks that stall
dialectal ASR. First, general-purpose multilingual speech decoders
\citep{qwen3asr2026} are starved of diverse, decontaminated dialectal
audio \citep{mdvc2024, casablanca2024} and allocate little vocabulary
capacity to Arabic-script vernacular morphology. Ordinary Darija words
fragment into long subword chains (2.29 tokens per whitespace word in
the Qwen3-ASR base vocabulary), inflating autoregressive decoding
latency on servers and precluding real-time deployment on edge hardware.
Second, standard evaluation metrics break down. Word and Character Error
Rates (WER and CER) compute normalized string edit distance against a
single reference transcript, penalizing legitimate variation in script
choice, clitic spacing, or vowel spelling as heavily as a completely
misrecognized word
\citep{ali2019variability, hamed2023codeswitch, messaoudi2024tunisian}.
Prior remedies---spanning social-text variant dictionaries
\citep{ali2017werd}, script transliteration \citep{choudhury2026snwer},
LLM-generated variant lattices \citep{bansal2026oiwer}, and contextual
embedding scores
\citep{zhang2020bertscore, hirschberg2021swer, elmadany2023aradiawer, sasindran2024semascore}---partially
soften isolated word mismatches but struggle when multi-word clitic
splits or numeral expansions desynchronize token alignments across
scripts
\citep{generativevsencoder2026, hfopenasrhindi2026, sarvam2026indic}.

Here we show that dialectal ASR modeling and evaluation are best solved
as a single, co-designed problem: \textbf{training benefits from a
consistent script convention and a dialect-matched vocabulary that
concentrate probability mass and compress token sequences, whereas
evaluation requires a semantic metric invariant to surface conventions}.
We curate 1.51 million strictly video-decontaminated Darija clips
($\approx 10{,}000\text{ hours}$) transcribed under an explicit
bilingual script convention, replace the multilingual vocabulary with an
89,000-token Darija byte-level BPE tokenizer, and fine-tune open-weight
encoder--decoder models at 0.6B and 1.7B parameter scales
(\textbf{fihrIA-ASR}). In parallel, we formalize a span-level
\textbf{Semantic Error Rate (SER)} protocol \citep{interactiveasr2026}
and validate LLM judges against 2,006 native-speaker annotations.
Controlled ablations confirm that dialect-adapted tokenization
accelerates server decoding by $1.65\times$--$1.67\times$ without
sacrificing accuracy, while span-level SER reduces human-calibration
error nearly seven-fold relative to WER and outperforms 11 alternative
metrics. Together, these advances deliver state-of-the-art open-weight
efficiency---running $7.1\times$ faster than Voxtral Mini 4B
\citep{voxtral2026} on a single H100 GPU and $5.98\times$ faster than
real time in 721~MB on a consumer laptop CPU---while establishing a
rigorous evaluation standard for unstandardized speech.

\section{Results}\label{sec:results}

\subsection{Dialect-adapted tokenization accelerates decoding without sacrificing accuracy}\label{sec:tokenization}

\begin{figure}[t]
\centering
\includegraphics[width=\linewidth]{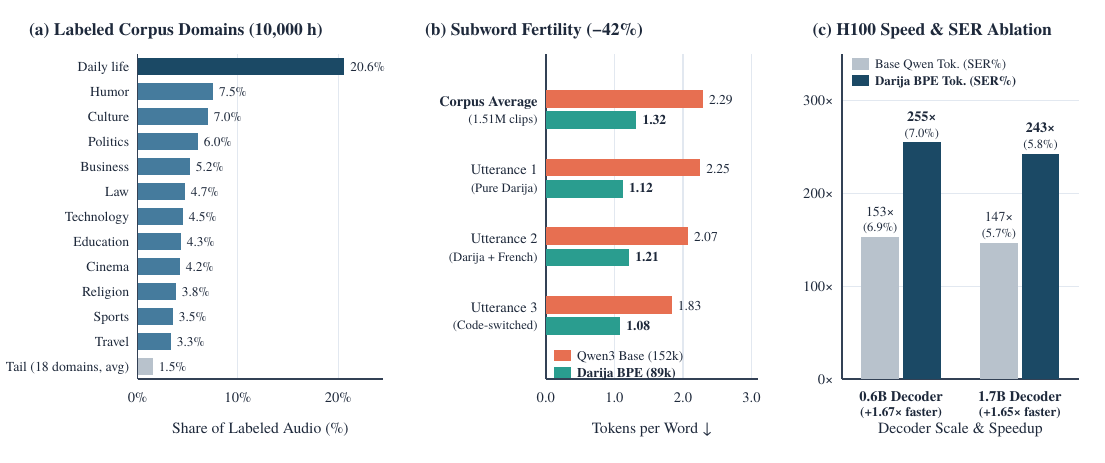}
\caption{\textbf{Dialect-adapted BPE tokenization compresses Darija sequences by 42\% and accelerates decoding without accuracy loss.} \textbf{a}, Topical distribution of the 10,000-hour labeled training pool across 460 Moroccan YouTube channels (1,508,646 decontaminated clips); conversational domains dominate while specialist engineering domains sit in the long tail. \textbf{b}, Subword fertility (tokens per whitespace word) across the full corpus and three representative utterances, comparing the 151,936-token Qwen3-ASR base vocabulary against our 89,000-token Darija BPE vocabulary. \textbf{c}, Controlled H100 batch-32 ablation at 0.6B and 1.7B parameter scales showing $1.67\times$ and $1.65\times$ real-time throughput gains with SER (parentheses) preserved within $0.1\text{ percentage points}$.}
\label{fig:corpus_tok}
\end{figure}

To overcome data scarcity without risking evaluation leakage, we
assembled 36,657 hours of public Moroccan YouTube audio across 460
channels spanning everyday conversation, humor, culture, politics, and
business, with specialist scientific and engineering domains in the long
tail (Figure~\ref{fig:corpus_tok}a). After voice-activity
segmentation and strict video-level decontamination---purging all 1,848
clips originating from any source video represented in our held-out
evaluation pool---we obtained 1,508,646 supervised clips
($\approx 10{,}000\text{ hours}$) transcribed with Gemini under an
explicit bilingual convention: Moroccan Darija and Arabic words appear
in Arabic script, whereas spoken French and English spans retain
standard Latin orthography (Section~\ref{sec:methods}). Although external human
transcripts often transliterate loanwords into Arabic script, enforcing
a single script convention during training prevents the decoder from
dividing probability mass across orthographically disjoint token
sequences for identical acoustic inputs.

In encoder--decoder speech architectures such as Qwen3-ASR
\citep{qwen3asr2026}, the audio encoder processes a waveform in a single
forward pass, whereas the language-model decoder generates text
autoregressively; end-to-end latency therefore scales linearly with
output token length. Because Qwen3-ASR's base 151,936-token vocabulary
is tailored to high-resource languages, it fragments Arabic-script
Darija into 2.29 subwords per whitespace word across our corpus
(Figure~\ref{fig:corpus_tok}b). To eliminate this bottleneck, we
trained an 89,000-token byte-level byte-pair encoding (BPE) tokenizer on
our Darija training transcripts supplemented with French and English
text. The adapted vocabulary reduces subword fertility by 42\% (from
2.29 to 1.32 tokens per word), compressing representative Darija and
code-switched utterances from 18 to 9 tokens and from 29 to 17 tokens,
and halving elided French forms such as ``l'économie'' and
``l'objectif'' from 4 tokens to 2. We transferred pretrained embeddings
for all 33,762 shared tokens, mean-initialized the 55,238 new dialectal
tokens, and stabilized adaptation via a two-stage schedule that warms up
token embeddings before fine-tuning the full decoder with a frozen audio
encoder (Section~\ref{sec:methods}).

To isolate the causal effect of vocabulary replacement from training
data, we trained matched control models at both 0.6B and 1.7B scales
using identical supervision, augmentation, and optimization schedules
while retaining the base 151,936-token Qwen vocabulary. Across both
scales, replacing the tokenizer leaves recognition fidelity virtually
identical ($\Delta\text{WER} \le 0.3\text{ percentage points [pp]}$;
$\Delta\text{SER} = 0.1\text{ pp}$) while accelerating batch-32 H100
inference by $1.67\times$ at 0.6B ($153\times \to 255\times$ real
time) and $1.65\times$ at 1.7B ($147\times \to 243\times$ real time;
Figure~\ref{fig:corpus_tok}c)---approaching the theoretical
$1/(1 - 0.42) = 1.72\times$ autoregressive speedup ceiling.

\subsection{Span-level semantic evaluation resolves orthographic confounding}\label{sec:ser}

Surface edit distance cannot reliably separate orthographic convention
from acoustic recognition quality in unstandardized speech. In our
human-annotated validation cohort, one utterance pair with zero
native-speaker semantic errors incurred a WER of 82.4\% purely from
clitic spacing and loanword transliteration, whereas another pair with
60\% genuinely misrecognized words received a nearly identical WER of
81.0\%. To decouple meaning from surface spelling, we formalized
span-level \textbf{Semantic Error Rate (SER)}, which aligns reference
($R$) and hypothesis ($H$) word spans and partitions surface
discrepancies into meaning-preserving \emph{acceptable variations} (zero
penalty: dialectal spelling, clitic splits, cross-script loanwords,
punctuation, diacritics, and equivalent numeral forms) and
meaning-altering \emph{semantic errors} (deletions, insertions, or
substitutions). Utterance-level SER is defined symmetrically on
$[0, 100\%]$ as
\[
\text{SER}(R, H) = 100 \times \frac{n_{\text{err}, R} + n_{\text{err}, H}}{W_R + W_H},
\]
where $W_R$ and $W_H$ denote whitespace word counts and
$n_{\text{err}, R}, n_{\text{err}, H}$ denote words inside aligned
error spans. Because SER is bounded per utterance, an isolated
repetition loop cannot drive the corpus average above 100\%; we
therefore report SER alongside median and micro WER/CER so that semantic
fidelity and pathological decoding loops are captured jointly.

\begin{figure}[t]
\centering
\includegraphics[width=\linewidth]{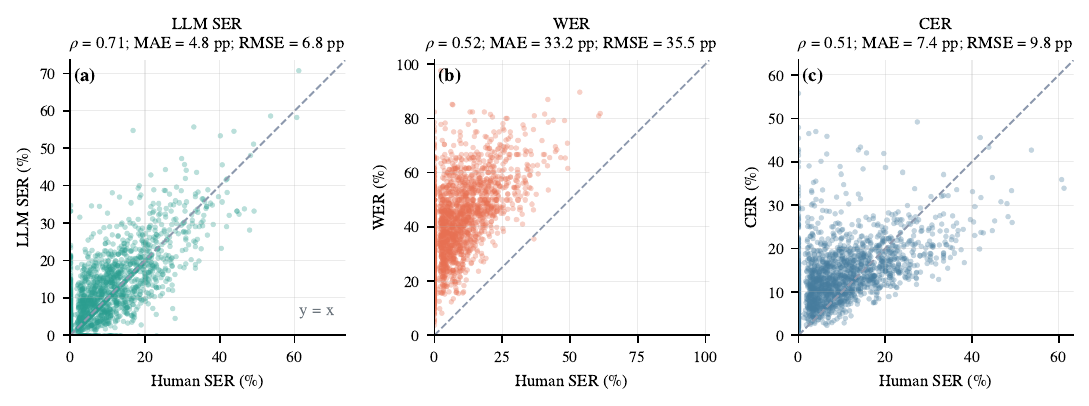}
\caption{\textbf{Span-level LLM SER tracks native-speaker judgments and eliminates orthographic inflation across $n = 2{,}006$ matched pairs.} Each panel plots an automatic metric against human SER (\%), with dashed diagonals ($y = x$) indicating ideal calibration. \textbf{a}, LLM SER (GPT-5.6 Luna) aligns closely with native-speaker judgments ($\rho = 0.71$, $\text{MAE} = 4.8\text{ pp}$). \textbf{b}, WER exhibits severe vertical inflation across the entire error range ($\rho = 0.52$, $\text{MAE} = 33.2\text{ pp}$). \textbf{c}, CER compresses scale relative to WER but remains weakly correlated with semantic errors ($\rho = 0.51$, $\text{MAE} = 7.4\text{ pp}$).}
\label{fig:utterance_agreement}
\end{figure}

To validate automated LLM judges (prompted to emit structured JSON span
alignments before computing SER; Section~\ref{sec:methods}) against native-speaker
perception, seven native Moroccan Darija speakers annotated 2,006
reference--hypothesis pairs spanning 507 unique utterances across five
ASR systems (Gemini, an early 1.7B development checkpoint fihrIA-ASR
v0.5, MoulSot \citep{moulsot2026}, Gemma-4-E4B, and Gemma-4-E2B; 79.1\%
of the 2,535 target grid). At the utterance level, our primary judge
(GPT-5.6 Luna) achieves a Spearman rank correlation of $\rho = 0.71$
(Pearson $r = 0.76$) and reduces mean absolute calibration error
nearly seven-fold relative to WER, from 33.2~pp down to 4.8~pp (+1.9~pp
bias versus +32.9~pp for WER; Figure~\ref{fig:utterance_agreement} and
Table~\ref{tbl:human}). Evaluating a second independent judge from a distinct
model family (Gemini 3.8 Flash) reproduces this agreement
($\rho = 0.72$, $r = 0.77$; cross-judge $\rho = 0.88$;
Table~\ref{tbl:secondjudge}). Across all
$\binom{5}{2} = 10$ pairwise system comparisons, LLM SER estimates
inter-system performance gaps with an MAE of just \textbf{1.09~pp}
($r = 0.95$)---more than three times more accurate than WER (3.51~pp)
and CER (3.68~pp)---and recovers the exact five-system human ordering in
100\% of 2,000 audio-cluster bootstrap resamples, whereas CER swaps
MoulSot and Gemma-4-E4B ($\rho = 0.70$; Figure~\ref{fig:gaps}).

The sharpest diagnostic test occurs on the 497 pairs (24.8\%) where
native speakers marked zero semantic errors
($\text{Human SER} = 0\%$). On this error-free subset, WER averages
\textbf{34.0\%} (with 82\% of flawless transcripts receiving
$\text{WER} > 20\%$), whereas LLM SER averages \textbf{4.2\%}
(Table~\ref{tbl:human} and Figure~\ref{fig:orthography}). Qualitative
case studies (Appendix~\ref{app:validation}) illustrate why: LLM SER pardons
prepositional clitic splitting ($\text{WER} = 82.4\%$, $\text{SER} = 3.8\%$),
digit-versus-word numeral expansion ($\text{WER} = 78.6\%$,
$\text{SER} = 0.0\%$), and Latin-script French code-switching
($\text{WER} = 75.6\%$, $\text{SER} = 11.4\%$), while still
penalizing genuine lexical or morphological shifts. Across a
comprehensive benchmark of \textbf{13 automatic metrics} spanning
LLM-aware judges, rule/dictionary normalizers, contextual embeddings,
and surface edit distances (Figure~\ref{fig:literature} and
Table~\ref{tbl:metrics}), LLM SER outperforms every alternative on both rank
correlation ($\rho = 0.71$ versus $0.60$ for runner-up SN-WER
\citep{choudhury2026snwer}) and calibration error
($\text{MAE} = 4.8\text{ pp}$ versus $7.4\text{ pp}$ for CER and
$9.1$--$34.3\text{ pp}$ for all others). Pre-alignment normalizers
(SN-WER, Norm-WER, LLM-WER) retain high calibration error
($22.8$--$25.2\text{ pp}$) because multi-word clitic splits and
numeral expansions desynchronize Levenshtein alignments, whereas
aggressive variant-lattice relaxation (OIWER-WER
\citep{bansal2026oiwer}, WERd-proxy \citep{ali2017werd}) lowers MAE to
9.4~pp at the cost of collapsing rank correlation to $\rho = 0.35$.

\subsection{Open-weight accuracy, multi-judge consensus, and external generalization}\label{sec:benchmarks}

\begin{figure}[t]
\centering
\includegraphics[width=\linewidth]{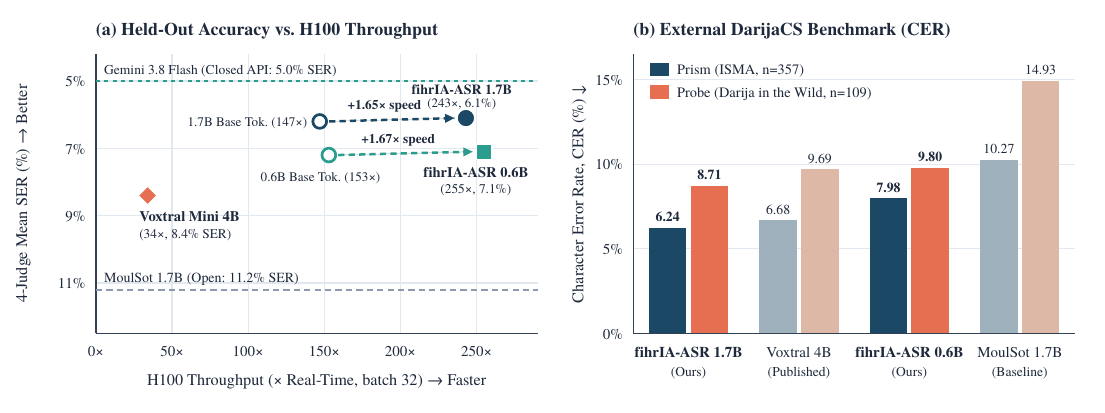}
\caption{\textbf{fihrIA-ASR establishes a new accuracy--throughput Pareto frontier on held-out and external Darija benchmarks.} \textbf{a}, Accuracy--throughput frontier on the 508-clip held-out benchmark (four-judge mean SER versus NVIDIA H100 batch-32 throughput; lower SER and higher throughput are better). Dashed arrows show the $1.65\times$--$1.67\times$ decoding speedup from replacing the base Qwen3-ASR tokenizer with our Darija BPE vocabulary at fixed model scale. \textbf{b}, Character Error Rate (CER) on the external DarijaCS benchmark across Prism (ISMA, $n=357$) and Probe (Darija in the Wild, $n=109$), comparing our 16-bit models against Voxtral Mini 4B's published scores and our local evaluations of MoulSot (Section~\ref{sec:methods}).}
\label{fig:overview}
\end{figure}

\begin{figure}[t]
\centering
\includegraphics[width=\linewidth]{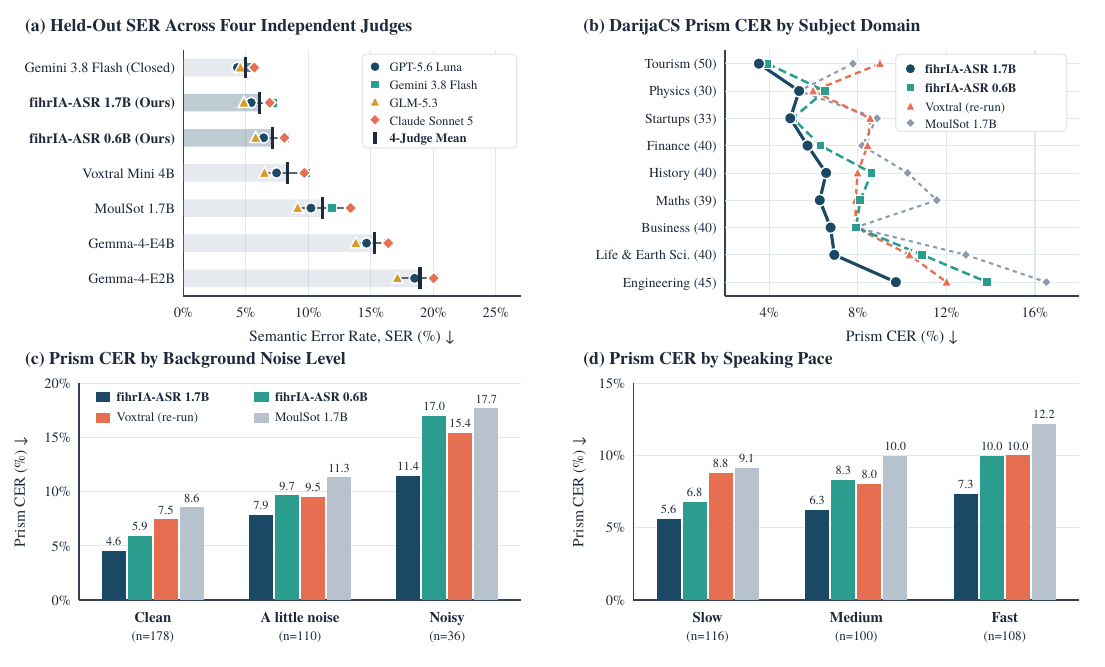}
\caption{\textbf{Multi-judge held-out profile and external DarijaCS subgroup robustness.} \textbf{a}, Held-out SER (\%) across four independent LLM judges (colored markers) and their unweighted mean (shaded bars and vertical ticks). All four judges unanimously rank fihrIA-ASR 1.7B first and fihrIA-ASR 0.6B second among open-weight models, ahead of Voxtral Mini 4B. \textbf{b}, DarijaCS Prism CER across all nine subject domains ($n=357$), where fihrIA-ASR 1.7B achieves the lowest error in every domain. \textbf{c}, Prism CER stratified by background noise level ($n=324$). \textbf{d}, Prism CER stratified by speaking pace ($n=324$).}
\label{fig:heldout_darijacs}
\end{figure}

We next benchmarked fihrIA-ASR (0.6B and 1.7B) against four open-weight
baselines (Voxtral Mini 4B Realtime Arabic \citep{voxtral2026}, MoulSot
1.7B \citep{moulsot2026}, Gemma-4-E4B, and Gemma-4-E2B) and three closed
commercial APIs (Gemini 3.8 Flash, GPT-Audio-Mini, and Inkling-Small) on
our 508-clip decontaminated held-out test set
($\approx 2.05\text{ hours}$). To guard against single-provider judge
bias, every transcript was scored independently by four LLM judges from
distinct model families---GPT-5.6 Luna, Gemini 3.8 Flash, GLM-5.3, and
Claude Sonnet 5---and ordered by unweighted mean SER (Figure~\ref{fig:overview}a,
Figure~\ref{fig:heldout_darijacs}a, and Table~\ref{tab:heldout-full}).

Across the four-judge mean, \textbf{fihrIA-ASR 1.7B achieves the lowest
SER among all open-weight systems (6.09\%)}, followed by
\textbf{fihrIA-ASR 0.6B (7.11\%)}, Voxtral Mini 4B (8.35\%), and MoulSot
1.7B (11.15\%), trailing only the closed teacher model Gemini 3.8 Flash
(4.95\%). Notably, our 0.6B model---despite using roughly one-seventh of
Voxtral's parameters and one-third of MoulSot's---outperforms Voxtral by
1.24~pp and MoulSot by 4.04~pp. Multi-judge disaggregation (Figure~\ref{fig:heldout_darijacs}a)
shows complete cross-provider consensus: \textbf{all four judges
unanimously rank fihrIA-ASR 1.7B first and fihrIA-ASR 0.6B second among
open-weight models} ($5.43\%$ GPT-5.6 Luna, $7.17\%$ Gemini 3.8 Flash,
$4.85\%$ GLM-5.3, and $6.91\%$ Claude Sonnet 5 for 1.7B; $6.42\%$,
$8.14\%$, $5.79\%$, and $8.09\%$ for 0.6B), reducing SER by 40\%--48\%
relative to MoulSot at 1.7B and outperforming Voxtral Mini 4B at both
scales under every evaluator. Alongside this unanimous accuracy lead at
1.7B, fihrIA-ASR 1.7B delivers a \textbf{$7.1\times$ server throughput
advantage} ($243\times$ versus $34\times$ real time on a single H100 GPU;
Figure~\ref{fig:overview}a). Comparing clip-median against corpus-micro
WER (Table~\ref{tab:heldout-full}) also demonstrates diagnostic
complementarity: MoulSot's median WER (42.3\%) masks a single-clip
autoregressive loop repeating ``gu'' roughly 8,000 times that drives its
micro WER to 91.1\% (micro CER 40.2\%), confirming why bounded SER and
micro WER should be reported together.

To verify external generalization under an independent protocol, we
evaluated open-weight systems on Morocco's public \textbf{DarijaCS}
benchmark \citep{darijacs2026} across its \textbf{Prism} (ISMA; 357
clips, $\approx 90\text{ min}$) and \textbf{Probe} (Darija in the
Wild; 109 clips, $\approx 15\text{ min}$) partitions using Voxtral's
greedy decoding and Arabic text normalizer (Figure~\ref{fig:overview}b
and Table~\ref{tab:darijacs-quant}). Against Voxtral Mini 4B's published numbers,
\textbf{fihrIA-ASR 1.7B achieves lower CER on both partitions} (6.24\%
versus 6.68\% on Prism; 8.71\% versus 9.69\% on Probe), while our
compact 0.6B model trails published Voxtral by 1.30~pp on Prism (7.98\%)
and nearly matches it on Probe (9.80\%). Moreover, our local Hugging
Face 16-bit replication of Voxtral suffered inflated surface CER (8.94\%
Prism, 12.11\% Probe) from subtle wrapper and streaming-chunk
differences, yet scoring those exact replicated transcripts with SER
restored the published Prism ordering (7.95\% Prism, 6.78\% Probe)---an
incidental demonstration of SER's invariance to preprocessing shifts.
Across Prism subgroups (Figure~\ref{fig:heldout_darijacs}b--d and
Tables~\ref{tab:darijacs-subject}--\ref{tab:darijacs-probe}), three structural
patterns emerge: (1) fihrIA-ASR 1.7B achieves the lowest CER and WER in
all nine subject domains, ranging from Tourism (3.53\% CER) to
Engineering (9.72\% CER)---mirroring the scarcity of engineering video
in Moroccan media (Figure~\ref{fig:corpus_tok}a); (2) acoustic
background noise drives a $2.5\times$ increase in 1.7B CER from clean
(4.56\%) to noisy clips (11.45\%), whereas fast speech adds only 1.71~pp
over slow speech; and (3) quantizing the 1.7B and 0.6B decoders from
16-bit to 4-bit precision shifts CER by less than 0.6~pp across both
partitions ($6.24\% \to 6.54\%$ for 1.7B and $7.98\% \to 7.98\%$ for
0.6B on Prism), confirming near-lossless compression.

\subsection{Sub-gigabyte, real-time transcription on consumer CPUs}\label{sec:edge}

\begin{figure}[t]
\centering
\includegraphics[width=\linewidth]{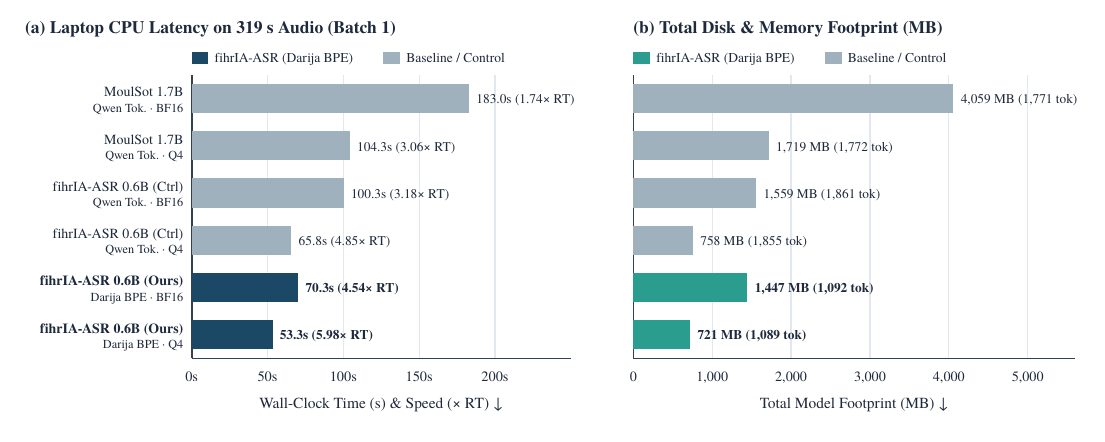}
\caption{\textbf{Tokenizer adaptation and 4-bit quantization enable $5.98\times$ real-time transcription in 721~MB on a laptop CPU.} Six-step ablation in \texttt{llama.cpp} (Intel Core Ultra 7 258V, 8 threads, batch size 1, 319~s of audio). \textbf{a}, End-to-end wall-clock latency and real-time throughput across configurations; combining the 0.6B scale, Darija BPE tokenizer ($1{,}861 \to 1{,}092$ generated tokens), and 4-bit quantization reduces total runtime $3.4\times$ ($183.0\text{ s} \to 53.3\text{ s}$) and lifts throughput from $1.74\times$ to $5.98\times$ real time. \textbf{b}, Total disk and memory footprint across configurations, dropping $5.6\times$ from $4{,}059\text{ MB}$ to $721\text{ MB}$.}
\label{fig:edge}
\end{figure}

To evaluate offline and on-device deployability, we exported the models
to GGUF format and profiled a six-step ablation in \texttt{llama.cpp} on
an Intel Core Ultra 7 258V laptop CPU (8 threads, batch size 1, 24 clips
totaling 319~s of audio; Figure~\ref{fig:edge} and
Table~\ref{tab:speed}). Transitioning from 16-bit
MoulSot 1.7B ($1.74\times$ real time, 4,059~MB) to 4-bit fihrIA-ASR
0.6B shrinks total disk and memory footprint 5.6-fold to \textbf{721~MB}
and lifts throughput to \textbf{$5.98\times$ real time}.

Comparing the six configurations reveals three multiplicative efficiency
gains on CPU: downsizing from 1.7B to 0.6B cuts 16-bit wall-clock
latency nearly in half ($183.0\text{ s} \to 100.3\text{ s}$;
$3.18\times$ real time); replacing the base Qwen vocabulary with our
Darija BPE tokenizer cuts generated tokens by 41.3\%
($1{,}861 \to 1{,}092$) and reduces 16-bit 0.6B wall-clock time to
$70.3\text{ s}$ ($4.54\times$ real time) without quantization; and
4-bit quantization further lowers total runtime to \textbf{53.3~s}
($5.98\times$ real time, $3.4\times$ faster end-to-end than 16-bit
MoulSot).

\section{Discussion}\label{sec:discussion}

Our results demonstrate that advancing speech recognition for
unstandardized, code-switched vernaculars requires co-designing
representation and evaluation rather than scaling general-purpose
multilingual models alone. When a spoken language lacks prescriptive
spelling and fluidly interleaves multiple scripts, training under a
consistent bilingual convention with a dialect-matched vocabulary
concentrates decoder probability mass and eliminates over 40\% of
autoregressive decoding steps. Equally important, decoupling semantic
fidelity from surface orthography via span-level SER removes a pervasive
measurement distortion that has long obscured genuine acoustic progress
in dialectal ASR. Because SER is bounded on $[0, 100\%]$, it
complements rather than replaces surface metrics: corpus-micro WER
remains indispensable for exposing rare autoregressive repetition loops
(such as MoulSot's 8,000-syllable loop), while surface CER and WER
remain appropriate when downstream products enforce a strict house
orthography. Reporting span-level SER alongside median and micro surface
error rates offers a transferable standard for Arabic dialects, Indic
code-switched speech, African vernaculars, and other unstandardized
languages.

Several limitations bound our conclusions and define clear priorities
for future work. First, because our 1.51-million-clip training pool was
transcribed by Gemini, fihrIA-ASR inherits stylistic habits and
occasional non-speech hallucinations from its teacher, which we mitigate
via lightweight non-speech stopping guards across both 0.6B and 1.7B
models (Table~\ref{tab:darijacs-probe}).
Furthermore, while our tokenizer ablation is causally controlled, the
bilingual script convention itself was not ablated against an
Arabic-only training control and remains a principled design choice
rather than an isolated causal factor. Second, our human validation
study achieved 79.1\% grid completion (2,006 / 2,535 pairs) with a
single native speaker per pair and evaluated an early 1.7B development
checkpoint (v0.5) without Voxtral Mini 4B; collecting multi-rater
annotations on a shared overlap subset is an important next step to
establish an exact human--human agreement ceiling and audit non-response
randomness. Third, while all four LLM judges unanimously rank fihrIA-ASR
1.7B first and fihrIA-ASR 0.6B second among open-weight models, absolute
SER levels vary by 2.0--3.3~pp across judge families, underscoring the
value of multi-family judge ensembles whenever comparing closely matched
systems.

\section{Methods}\label{sec:methods}

\subsection{Web-scale corpus curation and video-level decontamination}\label{sec:corpus}

We constructed a large-scale Moroccan Darija audio catalogue from public
Moroccan YouTube channels across three iterative channel-discovery
passes, recording channel-level topical metadata at acquisition. The raw
catalogue comprised 213,089 videos across 460 channels, totaling 36,657
hours of audio spanning news broadcasts, regional media, talk shows,
comedy, culinary programs, legal and financial commentary, education,
and daily-life vlogs. Voice activity detection and segmentation
partitioned raw audio into 11,060,528 speech segments (33,613 hours)
stored as 16-kHz mono 16-bit PCM; an initial 30-second window ceiling
was followed by a merging pass that joined adjacent short segments from
the same video to preserve syntactic continuity. From this segmented
pool, approximately 10,000 hours were transcribed using Gemini.

To guarantee zero overlap between training and evaluation, volunteers
manually transcribed excerpts from a held-out selection of YouTube
videos to form our 508-clip benchmark test set, and we enforced strict
\textbf{video-level decontamination}: every clip originating from any
source video represented in the evaluation pool---not merely the
annotated timestamp range---was purged from the training catalogue. This
removed 1,848 clips across 855 source videos, eliminating shared
speakers, room acoustics, channel jingles, and recurring topical
phrasing. Filtering out clips outside $[3.0\text{ s}, 30.0\text{ s}]$
and removing 7,441 transcripts exceeding 620 characters (the upper 0.5\%
tail, predominantly reflecting repetitive decoding loops) yielded the
final supervised training corpus of \textbf{1,508,646 clips}.

\subsection{Bilingual script convention}\label{sec:script-convention}

To prevent unconstrained cross-script variance during training, our
Gemini transcription prompt enforced two rules: (1) Moroccan Darija and
Arabic lexical items are written in Arabic script, and (2) spoken French
and English words or phrases are written in Latin script using standard
orthography (e.g., \textarabic{هادي هي} ``la discipline''). Secondary
dialectal choices---such as clitic attachment (\textarabic{فداركم}
versus \textarabic{في داركم}), numeral formatting, and short-vowel
spelling---were left to natural contextual distribution.

\subsection{Darija BPE tokenizer and two-stage fine-tuning}\label{sec:training}

We trained an 89,000-token byte-level BPE tokenizer on our 1.51M Darija
training transcripts supplemented with French and English text to
preserve compact subword coverage during code-switching. Vocabulary
surgery initialized the 33,762 tokens shared with Qwen3-ASR's base
151,936-token vocabulary \citep{qwen3asr2026} to their pretrained input
and output embedding vectors, while the 55,238 newly introduced Darija
tokens were initialized to the mean of all pretrained embeddings.

Because directly fine-tuning all decoder weights when 62\% of the
vocabulary shares a single mean-initialized vector can destabilize early
gradients, we used a two-stage adaptation schedule across four NVIDIA
H100 GPUs (learning rate $10^{-4}$): in \textbf{Stage 1 (embedding
warm-up)}, all transformer blocks and the audio encoder were frozen
while only the input and output token embedding matrices were optimized
for 2,000 text-only steps; in \textbf{Stage 2 (acoustic fine-tuning)},
the audio encoder remained frozen to preserve pretrained acoustic
representations while the full language-model decoder was fine-tuned on
all 1,508,646 audio--transcript pairs for up to 5 epochs (batch size 20
clips per GPU) with on-the-fly additive noise and music augmentation.
Checkpoints minimizing validation loss were selected at step 56,000
(0.6B; 1,447~MB in 16-bit precision) and step 50,000 (1.7B; 3,830~MB in
16-bit precision). Controlled baseline models at both scales were
trained identically using the base 151,936-token Qwen vocabulary.

\subsection{Span-level SER formalization and LLM judge protocol}\label{sec:ser-methods}

Both human annotators and automated LLM judges followed an identical
two-category span taxonomy: \emph{Acceptable Variations} (zero penalty:
dialectal spelling variants, prepositional/conjunction clitic splitting,
punctuation, vowel diacritics, cross-script loanword rendering, and
equivalent numeral representations) and \emph{Semantic Errors}
(penalized: any deletion, insertion, or substitution of content or
function words that alters, omits, or fabricates meaning). For automated
scoring, each LLM judge---blinded to ASR system identity---was prompted
with Darija-specific annotation rules requiring structured JSON output
listing all aligned variation and error spans prior to computing
$\text{SER}(R, H) = 100 \times (n_{\text{err}, R} + n_{\text{err}, H}) / (W_R + W_H) \in [0, 100]$.

\subsection{Native-speaker validation study and 13-metric benchmark}\label{sec:human-study}

Seven native Moroccan Darija speakers annotated reference--hypothesis
pairs via a custom web interface displaying both strings side by side,
highlighting and linking word spans corresponding to semantic errors
while leaving acceptable variations unmarked. The cohort spanned 507
unique utterances across five ASR systems (Gemini, fihrIA-ASR v0.5,
MoulSot, Gemma-4-E4B, and Gemma-4-E2B). Of $507 \times 5 = 2{,}535$
target pairs, 2,006 pairs (79.1\%; $\approx 401$ per system, each
rated by one native speaker) received both completed human annotation
and valid primary-judge output. System-level stability was assessed
using 2,000 audio-cluster bootstrap resamples. On the same 2,006 pairs,
we implemented and evaluated 12 competing metrics from the literature
spanning LLM-aware judges (SN-WER \citep{choudhury2026snwer}, LLM-WER,
OIWER-WER \citep{bansal2026oiwer}), rule/dictionary normalizers
(Norm-WER, S-WER proxy \citep{hirschberg2021swer}, WERd-proxy
\citep{ali2017werd}), contextual embeddings (SeMaScore
\citep{sasindran2024semascore}, BERTScore \citep{zhang2020bertscore},
AraDiaWER-proxy \citep{elmadany2023aradiawer}, SemDist), and surface
edit distances (WER, CER).

\subsection{Benchmark evaluation and hardware profiling}\label{sec:eval-methods}

On the 508-clip held-out benchmark ($\approx 2.05\text{ hours}$), nine
ASR systems were scored independently by four LLM judges via OpenRouter
(GPT-5.6 Luna [\texttt{openai/gpt-5.6-luna}], Gemini 3.8 Flash
[\texttt{google/gemini-3.8-flash}], GLM-5.3
[\texttt{z-ai/glm-5.3}], and Claude Sonnet 5
[\texttt{anthropic/claude-sonnet-5}]) alongside clip-median and
corpus-micro WER/CER. On the external DarijaCS benchmark
\citep{darijacs2026} (Prism $n=357$, Probe $n=109$), all models were
decoded greedily at temperature 0 and scored with Voxtral's Arabic text
normalizer plus our primary SER judge (GPT-5.6 Luna). For DarijaCS, our
fihrIA-ASR evaluations included two lightweight inference-stability
guards (a non-speech stopping threshold and a repetition-loop breaker);
MoulSot was evaluated in 4-bit precision, while our local Voxtral
replication used 16-bit weights in Hugging Face Transformers with greedy
decoding and the default 480-ms streaming delay. Server GPU throughput
was measured on a single NVIDIA H100 GPU at batch size 32 over the 508
held-out clips. Edge CPU latency and memory footprints were measured in
\texttt{llama.cpp} (GGUF format) on an Intel Core Ultra 7 258V laptop
CPU (8 threads, batch size 1) over 24 clips totaling 319~s of audio.

\subsection{Data and code availability}\label{sec:availability}

The \textbf{fihrIA-ASR model weights} (0.6B and 1.7B) and the
\textbf{508-clip held-out benchmark} (evaluation clips and expert human
reference transcripts, subject to underlying public source media terms)
are released with this work. The raw 36,657-hour video catalogue,
machine-generated training transcripts, training-video metadata,
individual annotator records, and internal analysis scripts remain
private. The external DarijaCS benchmark \citep{darijacs2026} is
governed by its original release terms.

\FloatBarrier
\bibliographystyle{unsrtnat}
\bibliography{references}

\begin{thebibliography}{22}
\providecommand{\natexlab}[1]{#1}
\providecommand{\url}[1]{\texttt{#1}}
\expandafter\ifx\csname urlstyle\endcsname\relax
  \providecommand{\doi}[1]{doi: #1}\else
  \providecommand{\doi}{doi: \begingroup \urlstyle{rm}\Url}\fi

\bibitem[Boumehdi and Yousfi(2024)]{mdvc2024}
Ahmed Boumehdi and Abdellah Yousfi.
\newblock {MDVC} corpus: Empowering {Moroccan} {Darija} speech recognition.
\newblock \emph{Indones. J. Electr. Eng. Comput. Sci.}, 34\penalty0
  (1):\penalty0 290--301, 2024.
\newblock URL \url{https://doi.org/10.11591/ijeecs.v34.i1.pp290-301}.

\bibitem[Zarnoufi et~al.(2020)Zarnoufi, Jaafar, Bachri, and
  Abik]{elouazizi2020manorm}
Randa Zarnoufi, Hamid Jaafar, Walid Bachri, and Mounia Abik.
\newblock {MANorm}: A normalization dictionary for {Moroccan} {Arabic} dialect
  written in {Latin} script.
\newblock In \emph{Proc. Workshop on Arabic Natural Language Processing
  (WANLP)}, 2020.
\newblock URL \url{https://aclanthology.org/2020.wanlp-1.14/}.

\bibitem[Sedrati et~al.(2025)Sedrati, Afifi, and
  Benkhadra]{sedrati2025darijawiki}
Anass Sedrati, Mounir Afifi, and Reda Benkhadra.
\newblock Standardizing {Darija}: Collaborative approaches in the {Moroccan}
  {Darija} {Wikipedia}.
\newblock \emph{Linguistica Posnaniensis}, 67\penalty0 (1), 2025.
\newblock URL \url{https://doi.org/10.14746/linpo.2025.67.1.4}.

\bibitem[{Qwen Team}(2026)]{qwen3asr2026}
{Qwen Team}.
\newblock {Qwen3-ASR} technical report.
\newblock \emph{Preprint at https://arxiv.org/abs/2601.21337}, 2026.

\bibitem[Ali et~al.(2024)]{casablanca2024}
Ahmed Ali et~al.
\newblock Casablanca: A multilingual, multidialectal {Arabic} speech corpus.
\newblock In \emph{Proc. EMNLP}, 2024.
\newblock URL \url{https://aclanthology.org/2024.emnlp-main.1211/}.

\bibitem[Ali et~al.(2019)Ali, Khalifa, and Habash]{ali2019variability}
Ahmed Ali, Salam Khalifa, and Nizar Habash.
\newblock Towards variability-resistant dialectal speech evaluation.
\newblock In \emph{Proc. Interspeech}, 2019.
\newblock URL
  \url{https://www.isca-archive.org/interspeech_2019/ali19_interspeech.html}.

\bibitem[Hamed et~al.(2023)]{hamed2023codeswitch}
Inas Hamed et~al.
\newblock Evaluating code-switched and dialectal {Arabic} {ASR} with human
  acceptability.
\newblock In \emph{Proc. IEEE Spoken Language Technology Workshop (SLT)}, 2023.
\newblock URL \url{https://arxiv.org/abs/2211.16319}.

\bibitem[Messaoudi et~al.(2024)]{messaoudi2024tunisian}
Oussama Messaoudi et~al.
\newblock Automatic speech recognition for {Tunisian} {Arabic} dialect with
  code-switching.
\newblock In \emph{Proc. IEEE ICASSP}, 2024.
\newblock URL \url{https://arxiv.org/abs/2309.11327}.

\bibitem[Ali et~al.(2017)Ali, Nakov, Bell, and Renals]{ali2017werd}
Ahmed Ali, Preslav Nakov, Peter Bell, and Steve Renals.
\newblock {WERd}: Using social text spelling variants for evaluating dialectal
  speech recognition.
\newblock In \emph{IEEE Automatic Speech Recognition and Understanding Workshop
  (ASRU)}, 2017.
\newblock URL \url{https://arxiv.org/abs/1709.07484}.

\bibitem[Pattnayak(2026)]{choudhury2026snwer}
Priyaranjan Pattnayak.
\newblock {SN-WER}: Script-normalized {WER} for multi-script {Indic} {ASR}
  evaluation.
\newblock In \emph{Proc. MeLLM}, 2026.
\newblock URL \url{https://aclanthology.org/2026.mellm-1.24.pdf}.

\bibitem[Bhogale et~al.(2026)Bhogale, Javed, John, et~al.]{bansal2026oiwer}
Kaushal~Santosh Bhogale, Tahir Javed, Greeshma~Susan John, et~al.
\newblock Towards orthographically-informed evaluation of speech recognition
  systems for {Indian} languages.
\newblock In \emph{Proc. IEEE ICASSP}, 2026.
\newblock URL \url{https://arxiv.org/abs/2603.00941}.

\bibitem[Zhang et~al.(2020)]{zhang2020bertscore}
Tianyi Zhang et~al.
\newblock {BERTScore}: Evaluating text generation with {BERT}.
\newblock In \emph{Proc. International Conference on Learning Representations
  (ICLR)}, 2020.
\newblock URL \url{https://arxiv.org/abs/1904.09675}.

\bibitem[Roy(2021)]{hirschberg2021swer}
Somnath Roy.
\newblock Semantic-{WER}: A unified metric for the evaluation of {ASR}
  transcripts for end usability.
\newblock \emph{Preprint at https://arxiv.org/abs/2106.02016}, 2021.

\bibitem[Elmadany et~al.(2023)]{elmadany2023aradiawer}
Abdelrahim Elmadany et~al.
\newblock {AraDiaWER}: A dialect-aware metric for evaluating {Arabic} {ASR}
  systems.
\newblock In \emph{Proc. Field Matters Workshop}, 2023.
\newblock URL \url{https://aclanthology.org/2023.fieldmatters-1.8/}.

\bibitem[Sasindran et~al.(2024)]{sasindran2024semascore}
Santhosh Sasindran et~al.
\newblock {SeMaScore}: A new evaluation metric for automatic speech recognition
  tasks.
\newblock In \emph{Proc. Interspeech}, 2024.
\newblock URL \url{https://arxiv.org/abs/2401.07506}.

\bibitem[Ba{\~n}eras-Roux et~al.(2026)Ba{\~n}eras-Roux, Kumar, Khalil,
  Burdisso, Motlicek, Liu, Rouvier, Wottawa, and
  Dufour]{generativevsencoder2026}
Thibault Ba{\~n}eras-Roux, Shashi Kumar, Driss Khalil, Sergio Burdisso, Petr
  Motlicek, Shiran Liu, Mickael Rouvier, Jane Wottawa, and Richard Dufour.
\newblock Generative vs.\ encoder large language models for {ASR} evaluation: A
  comparative study.
\newblock \emph{Preprint at https://doi.org/10.48550/arXiv.2608.25574}, 2026.

\bibitem[{Hugging Face}(2026)]{hfopenasrhindi2026}
{Hugging Face}.
\newblock The {Open} {ASR} {Leaderboard} adds its first {Global} {South}
  language.
\newblock Hugging Face Blog, 2026.
\newblock URL
  \url{https://huggingface.co/blog/open-asr-leaderboard-global-south}.

\bibitem[{Sarvam AI}(2026)]{sarvam2026indic}
{Sarvam AI}.
\newblock Evaluating {Indian}-language {ASR}: Beyond {WER} to {LLM} and
  semantic metrics.
\newblock Engineering blog post, 2026.
\newblock URL \url{https://www.sarvam.ai/blogs/evaluating-indian-language-asr}.

\bibitem[Li et~al.(2026)]{interactiveasr2026}
Jian Li et~al.
\newblock Interactive {ASR}: Towards human-like interaction and semantic
  coherence evaluation for agentic speech recognition.
\newblock \emph{Preprint at https://arxiv.org/abs/2604.09121}, 2026.

\bibitem[{Mistral AI}(2026)]{voxtral2026}
{Mistral AI}.
\newblock {Voxtral} {Mini} {4B} {Realtime} {Arabic}.
\newblock Hugging Face model card, 2026.
\newblock URL
  \url{https://huggingface.co/mistralai/Voxtral-Mini-4B-Realtime-Arabic}.

\bibitem[{AtlasIA}(2026)]{moulsot2026}
{AtlasIA}.
\newblock {MoulSot} v0.3: Automatic speech recognition for {Moroccan} {Darija}.
\newblock Hugging Face model card, 2026.
\newblock URL \url{https://huggingface.co/atlasia/moulsot.v0.3}.

\bibitem[{Ministry of Artificial Intelligence, Digital Transformation and
  Administration Reform}(2026)]{darijacs2026}
{Ministry of Artificial Intelligence, Digital Transformation and Administration
  Reform}.
\newblock {DarijaCS}: A public benchmark for {Moroccan} {Darija} speech
  recognition.
\newblock Hugging Face dataset, 2026.
\newblock URL
  \url{https://huggingface.co/datasets/Morocco-MITNRA-Labs/DarijaCS-asr-eval}.
\newblock Released 10 November 2026; Prism (ISMA) and Probe (Darija in the
  Wild) partitions.

\end{thebibliography}

\clearpage
\appendix
\counterwithin{table}{section}
\counterwithin{figure}{section}

\section{Human Validation and Qualitative Zero-Error Case Studies}\label{app:validation}

\begin{figure}[!htbp]
\centering
\includegraphics[width=0.72\linewidth]{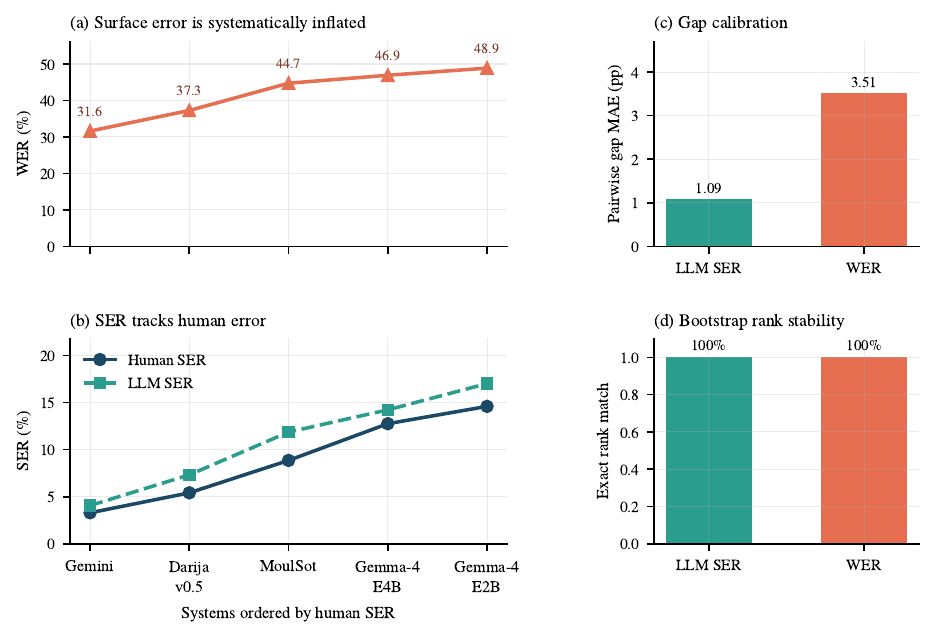}
\caption{\textbf{System ordering and pairwise gap calibration on the human-study cohort ($n = 2{,}006$).} \textbf{a}, Model-level WER is uniformly inflated by $>30\text{ pp}$ above human SER. \textbf{b}, LLM SER closely tracks both the trajectory and absolute scale of native-speaker error rates. \textbf{c}, Mean absolute error across all 10 pairwise inter-system gaps ($1.09\text{ pp}$ for LLM SER versus $3.51\text{ pp}$ for WER). \textbf{d}, Exact five-system ranking recovery probability across 2,000 audio-cluster bootstrap resamples.}
\label{fig:gaps}
\end{figure}

\begin{figure}[!htbp]
\centering
\includegraphics[width=0.76\linewidth]{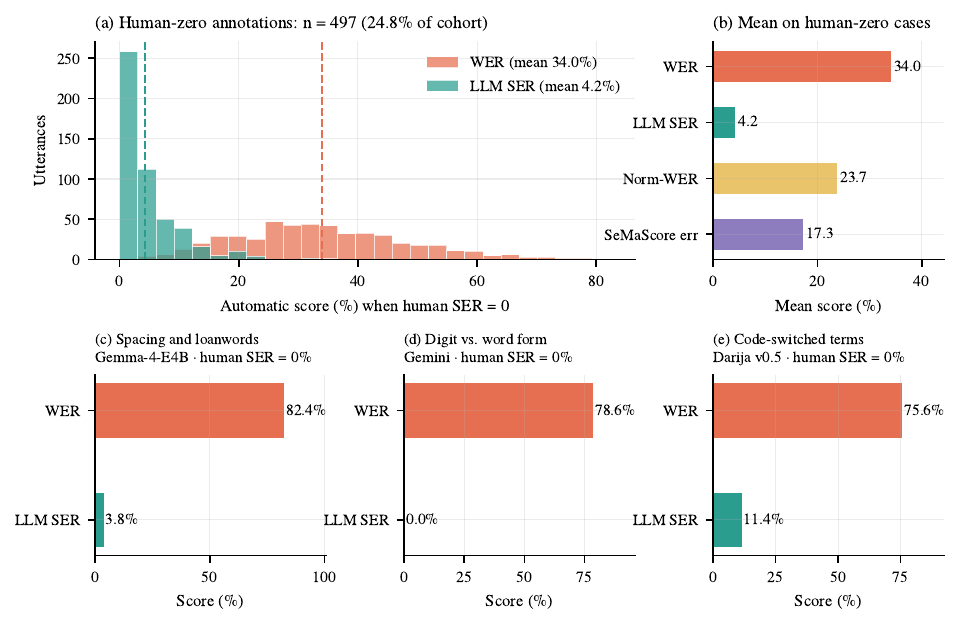}
\caption{\textbf{Orthographic variation without semantic error ($n = 497$ human-zero transcripts).} \textbf{a}, Distribution of automatic WER and LLM SER conditioned on $\text{Human SER} = 0\%$; vertical dashed lines indicate subset means (34.0\% WER versus 4.2\% LLM SER). \textbf{b}, Subset mean scores comparing WER, LLM SER, Norm-WER, and SeMaScore error. \textbf{c--e}, Three representative utterances where native speakers marked zero semantic errors yet WER exceeded 75\% due to clitic spacing and loanword script, digit-versus-word numerals, and French code-switching.}
\label{fig:orthography}
\end{figure}

\begin{figure}[!htbp]
\centering
\includegraphics[width=0.92\linewidth]{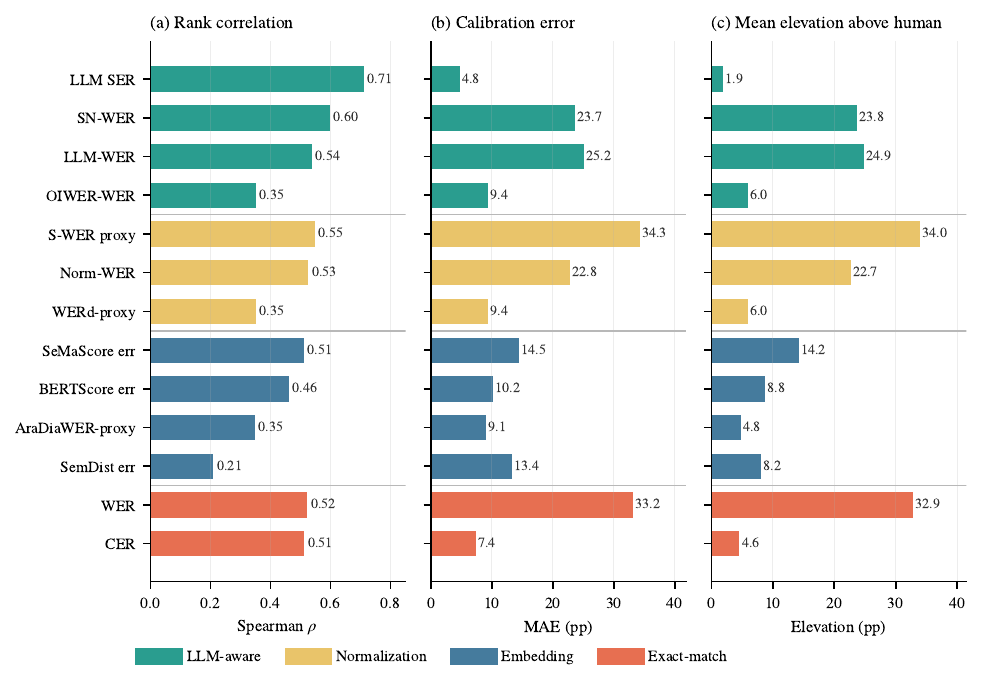}
\caption{\textbf{Benchmark of 13 automatic evaluation metrics against native-speaker SER ($n = 2{,}006$).} Metrics are grouped by family (LLM-aware, Normalization, Embedding, and Exact-match) and ordered by rank correlation within each family. \textbf{a}, Utterance-level Spearman rank correlation $\rho$ (higher is better). \textbf{b}, Calibration mean absolute error in percentage points (lower is better). \textbf{c}, Mean score elevation above human SER in percentage points (closer to zero is better).}
\label{fig:literature}
\end{figure}

Tables~\ref{tbl:human}--\ref{tbl:metrics} and
Figures~\ref{fig:gaps}--\ref{fig:literature} report the complete
native-speaker validation statistics, cross-judge consistency (GPT-5.6
Luna versus Gemini 3.8 Flash), pairwise system-gap calibration,
zero-error orthographic failure distributions, and 13-metric benchmark
across $n = 2{,}006$ matched pairs.

\begin{table}[htbp]
\centering
\small
\setlength{\tabcolsep}{4.8pt}
\caption{Validation of automatic metrics against native-speaker SER across the $n = 2{,}006$ human-study cohort (507 utterances $\times$ 5 systems; lower error is better). System-level Human SER is macro-averaged across utterances, while automatic metrics are micro-pooled over the matched cohort. Bottom rows report pair-level agreement, calibration error on the $n = 497$ human-zero subset, and pairwise inter-system gap MAE across all $\binom{5}{2} = 10$ system pairs.}
\label{tbl:human}
\begin{tabular}{@{}lrrrrr@{}}
\toprule
System / Summary Statistic & Pairs ($n$) & Human SER & LLM SER & WER & CER \\
\midrule
Gemini & 400 & \textbf{3.29} & \textbf{4.06} & \textbf{31.62} & \textbf{8.50} \\
fihrIA-ASR v0.5 (1.7B dev.) & 401 & 5.41 & 7.32 & 37.26 & 13.67 \\
MoulSot 1.7B \citep{moulsot2026} & 401 & 8.85 & 11.86 & 44.73 & 15.74 \\
Gemma-4-E4B & 401 & 12.75 & 14.22 & 46.91 & 14.66 \\
Gemma-4-E2B & 403 & 14.59 & 17.01 & 48.87 & 15.48 \\
\midrule
Utterance Spearman $\rho$ / Pearson $r$ ($\uparrow$) & 2,006 & --- & \textbf{0.71 / 0.76} & 0.52 / 0.54 & 0.51 / 0.48 \\
Utterance MAE / RMSE vs.\ Human (pp $\downarrow$) & 2,006 & --- & \textbf{4.8 / 6.8} & 33.2 / 35.5 & 7.4 / 9.8 \\
Mean score when $\text{Human SER} = 0\%$ ($n=497$, $\downarrow$) & 497 & 0.00 & \textbf{4.22} & 34.04 & 10.35 \\
Pairwise system-gap MAE across 10 pairs (pp $\downarrow$) & 10 & --- & \textbf{1.09} & 3.51 & 3.68 \\
\bottomrule
\end{tabular}
\end{table}

\begin{table}[htbp]
\centering
\small
\caption{Cross-judge consistency comparing two independent LLM SER judges (GPT-5.6 Luna and Gemini 3.8 Flash) against native-speaker annotations across the $n = 2{,}006$ validation cohort.}
\label{tbl:secondjudge}
\begin{tabular}{@{}lrr@{}}
\toprule
Evaluation Quantity & GPT-5.6 Luna & Gemini 3.8 Flash \\
\midrule
Utterance-level Spearman $\rho$ vs.\ Human SER & 0.711 & 0.725 \\
Utterance-level Pearson $r$ vs.\ Human SER & 0.765 & 0.771 \\
Utterance-level MAE vs.\ Human SER (pp) & \textbf{4.75} & 5.45 \\
Utterance-level RMSE vs.\ Human SER (pp) & \textbf{6.82} & 7.68 \\
Mean score elevation above Human SER (pp) & \textbf{+1.92} & +3.85 \\
Mean score on Human-Zero subset ($n=497$, \%) & \textbf{4.22} & 5.35 \\
Exact 5-system rank match (2,000 bootstrap resamples) & 100\% & 100\% \\
Cross-judge utterance Spearman $\rho$ / Pearson $r$ & \multicolumn{2}{c}{0.877 / 0.892} \\
\bottomrule
\end{tabular}
\end{table}

Below we reproduce the complete Arabic and Latin transcripts for the
three representative human-zero pairs ($\text{WER} > 75\%$) shown in
Figure~\ref{fig:orthography}c--e:

\paragraph{Case 1: Prepositional clitic attachment and proper-noun transliteration (Gemma-4-E4B).}
\begin{itemize}
\item \emph{Reference:}
  \textarabic{وحنا محتاجين مرا متعلمة، ولكن التعلم ماشي معناه هو الاختلاط. اليوم راه يمكن ليك تقرا فداركم فستانفورد، وكامبريدج، وإم آي تي، وأوبن كورس وير}
\item \emph{Hypothesis:}
  \textarabic{و حنا محتاجين مرا متعلمة ولكن التعلم ماشي المعنى هو الاختلاط اليوم راه يمكن ليك تقرا في داركم في ستانفورد و كامبريدج و ام آي تي و اوبن كورس}
\item \emph{Scores and mechanism:} $\text{Human SER} = 0.0\%$,
  $\text{LLM SER} = 3.8\%$, $\text{WER} = 82.4\%$. Separating
  prefixed clitics (\textarabic{وحنا}, \textarabic{فداركم},
  \textarabic{فستانفورد} $\leftrightarrow$ \textarabic{و حنا},
  \textarabic{في داركم}, \textarabic{في ستانفورد}) triggers insertions
  plus substitutions on 14 of 17 words under WER, whereas LLM SER
  accepts all clitic splits and hamza variants, penalizing only the
  minor omission of the final particle \textarabic{وير} (``ware'').
\end{itemize}

\paragraph{Case 2: Digit representation versus multi-word spelled-out numerals (Gemini).}
\begin{itemize}
\item \emph{Reference:}
  \textarabic{وماشي غير الطوموبيلات الجديدة لي فيها ارتفاع كبير، حتى الطوموبيلات القديمة أرقام قياسية من ناحية التعاملات، كنشوفو 775000 عملية تحويل الملك}
\item \emph{Hypothesis:}
  \textarabic{و ماشي غير طوموبيلات الجديدة اللي فيها ارتفاع كبير، حتى طوموبيلات القديمة أرقام قياسية من ناحية التعاملات، كنشوفو سبعمية و خمسة و سبعين ألف}
\item \emph{Scores and mechanism:} $\text{Human SER} = 0.0\%$,
  $\text{LLM SER} = 0.0\%$, $\text{WER} = 78.6\%$. Expanding
  ``775000'' into six Arabic words
  (\textarabic{سبعمية و خمسة و سبعين ألف}) alongside minor spelling
  variants inflates WER to 78.6\%, whereas both native speakers and LLM
  SER assign 0.0\% error.
\end{itemize}

\paragraph{Case 3: Cross-script French code-switching (fihrIA-ASR v0.5).}
\begin{itemize}
\item \emph{Reference:}
  \textarabic{يعني هاد الطراجي لي غنضرب دابا، كون مشيت فالكار غادي ندير ثمانية ولا تسع سوايع، دابا غنديرو فساعة ونص. لي لاحظت الإخوان أن اليابانيين فالمو} $\ldots$
\item \emph{Hypothesis:} \textarabic{يعني هاد} ``trajet''
  \textarabic{اللي غنضرب دابا كون مشيت ف الكار كان غادي نديرو تمانية ولا تسعة د السوايع حنا دابا غنديروه ساعة ونص اللي لاحظتي أخويا أن الي} $\ldots$
\item \emph{Scores and mechanism:} $\text{Human SER} = 0.0\%$,
  $\text{LLM SER} = 11.4\%$, $\text{WER} = 75.6\%$. LLM SER pardons
  ``trajet'' $\leftrightarrow$ \textarabic{الطراجي}, clitic splitting
  (\textarabic{ف الكار}), and numeral spelling, while flagging the
  morphological person shift (\textarabic{نديرو} vs.~\textarabic{ندير},
  \textarabic{لاحظتي أخويا} vs.~\textarabic{لاحظت الإخوان}) to yield
  11.4\% SER rather than 75.6\% WER.
\end{itemize}

\begin{table}[!htbp]
\centering
\footnotesize
\setlength{\tabcolsep}{4.5pt}
\caption{Quantitative comparison of 13 automatic metrics against native-speaker SER across $n = 2{,}006$ pairs. Metrics labeled as proxies implement the cited methodology for Moroccan Darija.}
\label{tbl:metrics}
\resizebox{\linewidth}{!}{%
\begin{tabular}{@{}llrrrrr@{}}
\toprule
Metric & Family & Spearman $\rho$ $\uparrow$ & Pearson $r$ $\uparrow$ & MAE (pp) $\downarrow$ & RMSE (pp) $\downarrow$ & Zero-Error Mean (\%) $\downarrow$ \\
\midrule
\textbf{LLM SER (GPT-5.6)} & \textbf{LLM-aware} & \textbf{0.71} & \textbf{0.76} & \textbf{4.8} & \textbf{6.8} & \textbf{4.2} \\
SN-WER \citep{choudhury2026snwer} & LLM-aware & 0.60 & 0.63 & 23.7 & 26.5 & 22.8 \\
S-WER proxy \citep{hirschberg2021swer} & Normalization & 0.55 & 0.57 & 34.3 & 36.4 & 34.2 \\
LLM-WER & LLM-aware & 0.54 & 0.57 & 25.2 & 27.8 & 26.2 \\
Norm-WER & Normalization & 0.53 & 0.56 & 22.8 & 25.9 & 23.7 \\
WER & Exact-match & 0.52 & 0.54 & 33.2 & 35.5 & 34.0 \\
CER & Exact-match & 0.51 & 0.48 & 7.4 & 9.8 & 10.4 \\
SeMaScore err \citep{sasindran2024semascore} & Embedding & 0.51 & 0.55 & 14.5 & 17.3 & 17.3 \\
BERTScore err \citep{zhang2020bertscore} & Embedding & 0.46 & 0.48 & 10.2 & 12.2 & 13.7 \\
OIWER-WER \citep{bansal2026oiwer} & LLM-aware & 0.35 & 0.38 & 9.4 & 12.5 & 11.3 \\
WERd-proxy \citep{ali2017werd} & Normalization & 0.35 & 0.38 & 9.4 & 12.5 & 11.3 \\
AraDiaWER-proxy \citep{elmadany2023aradiawer} & Embedding & 0.35 & 0.29 & 9.1 & 13.0 & 11.0 \\
SemDist err & Embedding & 0.21 & 0.16 & 13.4 & 20.4 & 14.4 \\
\bottomrule
\end{tabular}%
}
\end{table}

\FloatBarrier

\section{Held-Out, DarijaCS, and Hardware Profiling Tables}\label{app:benchmarks}

\begin{table}[htbp]
\centering
\footnotesize
\setlength{\tabcolsep}{3.8pt}
\caption{Complete evaluation on the 508-clip held-out Darija benchmark, ordered by Mean SER (\%; lower is better). Both clip-level median and corpus-pooled micro WER/CER are reported alongside individual SER scores for all four independent LLM judges. Bold denotes the best open-weight result in each column.}
\label{tab:heldout-full}
\resizebox{\linewidth}{!}{%
\begin{tabular}{@{}ll rrrr rrrrr@{}}
\toprule
& & \multicolumn{4}{c}{Surface Error Rates (\%)} & \multicolumn{5}{c}{Semantic Error Rate, SER (\%) by Judge} \\
\cmidrule(lr){3-6} \cmidrule(lr){7-11}
System & Access & Med.\ WER & Micro WER & Med.\ CER & Micro CER & GPT-5.6 & Gemini & GLM-5.3 & Claude 5 & \textbf{Mean SER} \\
\midrule
Gemini 3.8 Flash & Closed & 26.9 & 28.4 & 6.8 & 8.5 & 4.32 & 5.24 & 4.57 & 5.68 & 4.95 \\
\midrule
\textbf{fihrIA-ASR 1.7B} & \textbf{Open} & \textbf{31.6} & \textbf{31.7} & 10.6 & 12.6 & \textbf{5.43} & \textbf{7.17} & \textbf{4.85} & \textbf{6.91} & \textbf{6.09} \\
\textbf{fihrIA-ASR 0.6B} & \textbf{Open} & 32.3 & 32.6 & \textbf{10.5} & 12.6 & 6.42 & 8.14 & 5.79 & 8.09 & 7.11 \\
Voxtral Mini 4B \citep{voxtral2026} & Open & 36.5 & 35.8 & 10.6 & \textbf{11.7} & 7.46 & 9.77 & 6.49 & 9.68 & 8.35 \\
MoulSot 1.7B \citep{moulsot2026} & Open & 42.3 & 91.1 & 13.0 & 40.2 & 10.21 & 11.87 & 9.15 & 13.38 & 11.15 \\
Gemma-4-E4B & Open & 43.8 & 44.7 & 12.8 & 13.7 & 14.66 & 16.35 & 13.80 & 16.39 & 15.30 \\
Gemma-4-E2B & Open & 46.2 & 46.8 & 14.0 & 14.8 & 18.50 & 20.06 & 17.13 & 20.03 & 18.93 \\
\midrule
GPT-Audio-Mini & Closed & 51.8 & 53.0 & 17.4 & 19.7 & 22.40 & 25.24 & 21.06 & 24.20 & 23.23 \\
Inkling-Small & Closed & 66.7 & 71.9 & 25.3 & 34.5 & 36.14 & 37.64 & 33.21 & 39.36 & 36.59 \\
\bottomrule
\end{tabular}%
}
\end{table}

\begin{table}[htbp]
\centering
\footnotesize
\setlength{\tabcolsep}{4.5pt}
\caption{Complete DarijaCS results \citep{darijacs2026} including 16-bit and 4-bit quantized fihrIA-ASR configurations across the Prism ($n=357$) and Probe ($n=109$) partitions (\%; lower is better). CER and WER follow Voxtral's Arabic normalization protocol; SER is scored by GPT-5.6 Luna.}
\label{tab:darijacs-quant}
\resizebox{\linewidth}{!}{%
\begin{tabular}{@{}l rrr rrr@{}}
\toprule
& \multicolumn{3}{c}{Prism Partition (ISMA, $n=357$)} & \multicolumn{3}{c}{Probe Partition (In the Wild, $n=109$)} \\
\cmidrule(lr){2-4} \cmidrule(lr){5-7}
System & CER (\%) $\downarrow$ & WER (\%) $\downarrow$ & SER (\%) $\downarrow$ & CER (\%) $\downarrow$ & WER (\%) $\downarrow$ & SER (\%) $\downarrow$ \\
\midrule
\textbf{fihrIA-ASR 1.7B (16-bit)} & \textbf{6.24} & \textbf{13.02} & \textbf{5.84} & \textbf{8.71} & \textbf{17.21} & \textbf{5.22} \\
\textbf{fihrIA-ASR 1.7B (4-bit)} & 6.54 & 13.67 & 6.19 & 9.23 & 18.23 & 5.77 \\
Voxtral Mini 4B (published \citep{voxtral2026}) & 6.68 & --- & --- & 9.69 & --- & --- \\
\textbf{fihrIA-ASR 0.6B (16-bit)} & 7.98 & 16.38 & 8.81 & 9.80 & 19.36 & 6.53 \\
\textbf{fihrIA-ASR 0.6B (4-bit)} & 7.98 & 16.43 & 8.68 & 9.84 & 19.57 & 7.04 \\
Voxtral Mini 4B (our 16-bit re-run) & 8.94 & 17.31 & 7.95 & 12.11 & 21.73 & 6.78 \\
MoulSot 1.7B \citep{moulsot2026} & 10.27 & 22.22 & 12.26 & 14.93 & 26.30 & 9.40 \\
\bottomrule
\end{tabular}%
}
\end{table}

\begin{table}[htbp]
\centering
\footnotesize
\setlength{\tabcolsep}{5pt}
\caption{DarijaCS Prism results stratified by subject domain ($n=357$). Each cell reports corpus-pooled CER / WER (\%; lower is better). Bold indicates the best CER and WER in each row.}
\label{tab:darijacs-subject}
\begin{tabular}{@{}l r rrrr@{}}
\toprule
Subject Domain & Clips ($n$) & \textbf{fihrIA-ASR 1.7B} & \textbf{fihrIA-ASR 0.6B} & Voxtral 4B (re-run) & MoulSot 1.7B \\
\midrule
Tourism & 50 & \textbf{3.53} / \textbf{9.19} & 3.91 / 10.27 & 9.00 / 16.43 & 7.78 / 17.80 \\
Physics & 30 & \textbf{5.35} / \textbf{8.72} & 6.52 / 9.79 & 5.98 / 10.64 & \textbf{5.35} / 11.49 \\
Startups & 33 & \textbf{4.95} / \textbf{10.56} & 5.06 / 11.44 & 8.56 / 16.20 & 8.87 / 19.54 \\
Finance & 40 & \textbf{5.73} / \textbf{11.75} & 6.32 / 13.80 & 8.44 / 15.78 & 8.20 / 17.34 \\
History & 40 & \textbf{6.57} / \textbf{14.44} & 8.62 / 18.46 & 7.99 / 18.37 & 10.25 / 22.49 \\
Maths & 39 & \textbf{6.28} / \textbf{13.82} & 8.11 / 16.36 & 7.90 / 15.36 & 11.57 / 23.45 \\
Business & 40 & \textbf{6.77} / \textbf{11.81} & 7.92 / 14.16 & 7.90 / 15.42 & 7.88 / 17.40 \\
Life and earth sciences & 40 & \textbf{6.94} / \textbf{14.82} & 10.91 / 21.49 & 10.33 / 19.84 & 12.88 / 28.08 \\
Engineering & 45 & \textbf{9.72} / \textbf{20.37} & 13.85 / 29.05 & 12.01 / 23.79 & 16.52 / 36.73 \\
\bottomrule
\end{tabular}
\end{table}

\begin{table}[htbp]
\centering
\footnotesize
\setlength{\tabcolsep}{5pt}
\caption{DarijaCS Prism results stratified by background noise level and speaking pace ($n=324$; the 33 startup clips carry distinct metadata tags and are omitted). Each cell reports CER / WER (\%; lower is better).}
\label{tab:darijacs-env}
\begin{tabular}{@{}ll r rrrr@{}}
\toprule
Dimension & Subgroup & Clips ($n$) & \textbf{fihrIA-ASR 1.7B} & \textbf{fihrIA-ASR 0.6B} & Voxtral 4B (re-run) & MoulSot 1.7B \\
\midrule
Background Noise & Clean & 178 & \textbf{4.56} / \textbf{10.90} & 5.94 / 13.58 & 7.45 / 14.88 & 8.55 / 19.32 \\
 & A little noise & 110 & \textbf{7.88} / \textbf{14.94} & 9.65 / 18.67 & 9.50 / 19.08 & 11.31 / 24.03 \\
 & Noisy & 36 & \textbf{11.45} / \textbf{21.37} & 17.03 / 30.48 & 15.42 / 25.92 & 17.68 / 35.36 \\
\midrule
Speaking Pace & Slow & 116 & \textbf{5.63} / \textbf{12.36} & 6.80 / 14.89 & 8.79 / 17.00 & 9.14 / 20.47 \\
 & Medium & 100 & \textbf{6.26} / \textbf{12.71} & 8.34 / 16.93 & 8.03 / 16.16 & 9.97 / 21.97 \\
 & Fast & 108 & \textbf{7.34} / \textbf{14.97} & 10.00 / 19.44 & 10.01 / 19.05 & 12.21 / 25.29 \\
\bottomrule
\end{tabular}
\end{table}

\begin{table}[htbp]
\centering
\footnotesize
\setlength{\tabcolsep}{5pt}
\caption{DarijaCS Probe results stratified by clip difficulty label (reporting all label groups with $n \ge 5$ clips). CS denotes code-switching. Each cell reports CER / WER (\%; lower is better).}
\label{tab:darijacs-probe}
\begin{tabular}{@{}l r rrrr@{}}
\toprule
Probe Difficulty Category & Clips ($n$) & \textbf{fihrIA-ASR 1.7B} & \textbf{fihrIA-ASR 0.6B} & Voxtral 4B (re-run) & MoulSot 1.7B \\
\midrule
No difficulty label & 23 & \textbf{5.31} / \textbf{10.62} & 5.87 / 12.93 & 7.75 / 15.24 & 8.23 / 16.63 \\
Ordinary CS & 38 & \textbf{7.61} / \textbf{15.91} & 8.60 / 18.27 & 13.82 / 22.99 & 14.81 / 25.98 \\
Tricky CS & 11 & \textbf{4.05} / 14.37 & 4.51 / \textbf{13.77} & \textbf{4.05} / \textbf{13.77} & 9.02 / 28.14 \\
Technical CS & 9 & \textbf{13.97} / \textbf{18.75} & 15.25 / 22.50 & 19.56 / 27.50 & 26.78 / 35.00 \\
Ordinary + Technical CS & 5 & \textbf{6.21} / \textbf{13.29} & 7.66 / 13.99 & 8.45 / 16.08 & 16.91 / 18.18 \\
Silence & 5 & \textbf{20.46} / \textbf{27.78} & 21.33 / 29.17 & 24.78 / 29.17 & 27.67 / 36.11 \\
\bottomrule
\end{tabular}
\end{table}

\begin{table}[htbp]
\centering
\footnotesize
\setlength{\tabcolsep}{3.5pt}
\caption{Complete server GPU throughput (1$\times$ NVIDIA H100, batch size 32, 508 clips totaling 2.05 hours) and laptop CPU edge deployment profiling (\texttt{llama.cpp}, Intel Core Ultra 7 258V, 8 threads, batch size 1, 24 clips totaling 319~s).}
\label{tab:speed}
\resizebox{\linewidth}{!}{%
\begin{tabular}{@{}ll rrr rrr@{}}
\toprule
& & \multicolumn{3}{c}{Server GPU (1$\times$ H100, Batch 32)} & \multicolumn{3}{c}{Laptop CPU (\texttt{llama.cpp}, Batch 1)} \\
\cmidrule(lr){3-5} \cmidrule(lr){6-8}
System Configuration & Tokenizer & Wall (s) & Clips/s & $\times$ RT $\uparrow$ & Wall (s) & Size (MB) $\downarrow$ & $\times$ RT $\uparrow$ \\
\midrule
Voxtral Mini 4B (16-bit) & Voxtral & 217.3 & 2.3 & 34$\times$ & --- & --- & --- \\
MoulSot 1.7B (16-bit) & Qwen Base (152k) & --- & --- & --- & 183.0 & 4,059 & 1.74$\times$ \\
MoulSot 1.7B (4-bit) & Qwen Base (152k) & --- & --- & --- & 104.3 & 1,719 & 3.06$\times$ \\
\midrule
fihrIA-ASR 1.7B (Control, 16-bit) & Qwen Base (152k) & 50.1 & 10.1 & 147$\times$ & --- & 4,059 & --- \\
\textbf{fihrIA-ASR 1.7B (Ours, 16-bit)} & \textbf{Darija BPE (89k)} & \textbf{30.3} & \textbf{16.8} & \textbf{243$\times$} & --- & 3,830 & --- \\
\midrule
fihrIA-ASR 0.6B (Control, 16-bit) & Qwen Base (152k) & 48.1 & 10.6 & 153$\times$ & 100.3 & 1,559 & 3.18$\times$ \\
fihrIA-ASR 0.6B (Control, 4-bit) & Qwen Base (152k) & --- & --- & --- & 65.8 & 758 & 4.85$\times$ \\
\textbf{fihrIA-ASR 0.6B (Ours, 16-bit)} & \textbf{Darija BPE (89k)} & \textbf{28.9} & \textbf{17.6} & \textbf{255$\times$} & 70.3 & 1,447 & 4.54$\times$ \\
\textbf{fihrIA-ASR 0.6B (Ours, 4-bit)} & \textbf{Darija BPE (89k)} & --- & --- & --- & \textbf{53.3} & \textbf{721} & \textbf{5.98$\times$} \\
\bottomrule
\end{tabular}%
}
\end{table}

\end{document}